\documentclass[9pt,conference]{IEEEtran}
\usepackage{amsmath,graphicx}
\usepackage{cite}
\usepackage[hidelinks]{hyperref}
\usepackage{multirow}
\usepackage{tabularx}
\usepackage{booktabs}
\usepackage{CJKutf8}
\usepackage{tablefootnote}
\usepackage{xcolor}
\usepackage[most]{tcolorbox}
\usepackage{paralist}
\usepackage{eso-pic}

\newsavebox{\tablebox}

\newif\ifanonymous
\anonymousfalse

\title{Tracking Evolving Needs: \\Discovering and Naming Dynamic Intents \\in Customer Service Dialogues}
\ifanonymous
\author{\IEEEauthorblockN{Anonymous Author(s)}
\IEEEauthorblockA{Affiliation withheld for review}}
\else
\author{\IEEEauthorblockN{Tzung-Sheng Lin\quad Shu-Yun Chen\quad Yun-Nung Chen}
\IEEEauthorblockA{National Taiwan University, Taipei, Taiwan \\
\texttt{r10922a24@csie.ntu.edu.tw}\quad \texttt{r14922136@csie.ntu.edu.tw}\quad \texttt{y.v.chen@ieee.org}}}
\fi

\begin{document}
\AddToShipoutPictureBG*{%
  \AtPageLowerLeft{%
    \raisebox{1.0cm}{\hspace{1.5cm}%
      \parbox{\dimexpr\paperwidth-3cm\relax}{\scriptsize\centering
        \copyright~2026 IEEE. Personal use of this material is permitted. Permission from IEEE must be obtained for all other uses, in any current or future media, including reprinting/republishing this material for advertising or promotional purposes, creating new collective works, for resale or redistribution to servers or lists, or reuse of any copyrighted component of this work in other works.
      }}}}
\maketitle
\begin{abstract}
Open-world dialogue systems must handle utterances with unseen intents, making new intent discovery (NID) an essential task.
We propose a novel NID framework that integrates contrastive learning with frozen large language model (LLM) embeddings to produce discriminative representations while preserving pretrained generalization. The modular pipeline explicitly separates embedding generation, representation learning, and clustering, allowing flexible adoption of future advances in LLMs or clustering techniques. To enhance interpretability in practice, we introduce an automatic naming mechanism that assigns human-readable labels to discovered intents, a crucial yet often overlooked component for real-world deployment.
In addition, we present a naming-based evaluation method that quantifies the alignment between system-generated and human-annotated intent names, directly reflecting the semantic quality of discovery results. Experiments on benchmark datasets and a challenging real-world multi-turn ASR corpus demonstrate the effectiveness, generalization, and robustness of our approach.\footnote{\url{https://github.com/MiuLab/IntentDiscovery}}
\end{abstract}
\section{Introduction}
\label{sec:intro}

Modern conversational AI systems, such as virtual assistants and customer service chatbots, heavily rely on intent classification. However, these systems are typically built under a closed-world assumption with a fixed set of predefined intents~\cite{zhang2024new, larson2019evaluation}. In practice, user needs evolve continuously. In banking services, for example, new queries frequently emerge as products, policies, and regulations change, making \textit{New Intent Discovery (NID)} a crucial capability. Since manual discovery through extensive log review is inherently subjective, expensive, and inefficient~\cite{shen2021semi}, there is a pressing need for automated NID approaches.

The NID task aims to identify and cluster user utterances that fall outside predefined intent categories. While foundational research has made strides in this area, it primarily focuses on single-turn intent detection in clean text environments~\cite{casanueva2020efficient}. Real-world conversational systems, conversely, must handle complex multi-turn dialogues and noisy ASR outputs, where intent boundaries are often blurred. Furthermore, discovering a cluster is only half the battle; real-world deployments demand human-readable labels aligned with product domains or service functionalities to support interpretability and operational integration. Existing methods either leave clusters unnamed or adopt rigid, unnatural templates~\cite{liu2021open}, which significantly limits their practical utility.

To address these challenges, we propose \textbf{TENN} (\textit{Tracking Evolving Needs and Naming}), a novel and practical framework for NID. TENN leverages contrastive learning on top of frozen Large Language Model (LLM) embeddings. We observe that while fine-tuning LLM embeddings is common, it often degrades their generalization capability on unseen intents. Therefore, TENN employs a \emph{lightweight} contrastive projector~\cite{gao2021simcse} to subtly refine the embedding space without altering the underlying pretrained representations. By pulling semantically similar utterances closer and pushing dissimilar ones apart, this design yields highly discriminative embeddings that produce well-separated, compact clusters for both known and novel intents.

Beyond representation learning, TENN addresses interpretability by automatically naming discovered intents. By identifying known-intent clusters first---a step prior methods overlook---we isolate novel clusters for an LLM to assign human-readable labels, reducing the need for manual inspection. Since conventional metrics (NMI, ARI) ignore label semantics, we introduce a naming-based evaluation methodology to directly quantify alignment with human annotations.

TENN features an explicitly decoupled pipeline (embedding, contrastive learning, clustering) enabling seamless LLM integration. Crucially, while our overarching goal is tracking evolving needs, this paper focuses on a robust batch clustering foundation. Although our offline evaluation omits continuous temporal drift, executing TENN periodically over log batches is precisely how operational systems track dynamic needs. As discussed in Section~\ref{sec:limitations}, this simplifies temporal complexity to solidify our foundation, leaving incremental streaming evaluation to future work.

In summary, our main contributions are 3-fold:
\begin{itemize}
\item \textbf{Novel NID Framework:} We propose \textbf{TENN}, a modular and highly adaptable framework that leverages contrastive learning on frozen LLM embeddings to generate discriminative representations for intent clustering without degrading the pretrained open-world generalization. TENN further introduces an automated naming mechanism that generates human-readable labels for discovered intents, enabling interpretable discovery of emerging user needs without manual inspection.

\item \textbf{Comprehensive Evaluation Methodology:} We introduce a rigorous evaluation suite featuring three key metrics: \textbf{Seen Intent Recognition Accuracy (Seen ACC)}, \textbf{Unseen Intent Discovery Accuracy (Unseen ACC)}, and the novel \textbf{Naming Accuracy (Naming ACC)}. This methodology enables the first systematic assessment of both structural clustering performance and the semantic quality of automatically generated intent labels.
\item \textbf{Robust Empirical Performance:} Extensive experiments on multilingual benchmarks and a challenging in-house ASR dataset demonstrate that TENN consistently achieves high reliability in both recognizing seen intents and discovering unseen ones, proving its effectiveness for real-world dialogue deployments.
\end{itemize}

\begin{figure*}[t!]
    \centering
    \includegraphics[width=.9\linewidth]{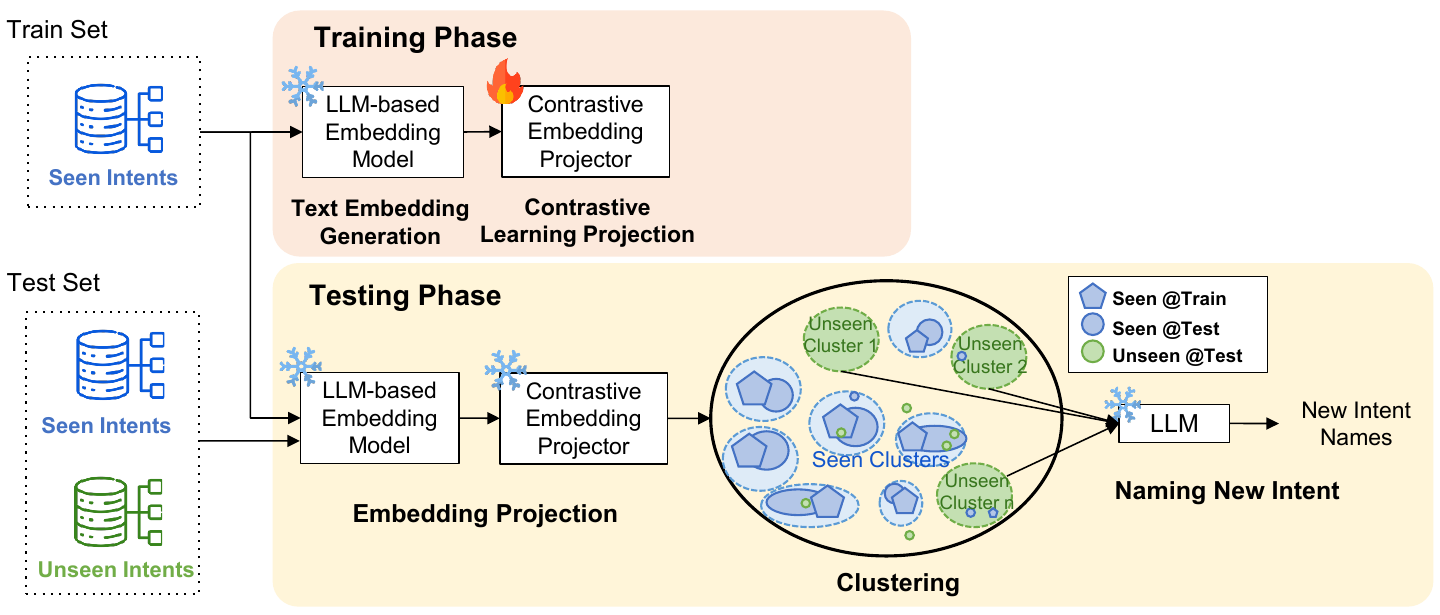}
    \vspace{-2mm}
    \caption{The illustration of the proposed TENN framework.}
    \label{fig:Proposed_Model}
    \vspace{-2mm}
\end{figure*}

\section{Related Work}
\label{sec:related}

\subsection{Open-World Intent Discovery}
Standard intent classification operates under a closed-set assumption, which fails when users express out-of-domain needs. Early open-world dialogue research focused on Out-of-Scope detection at inference time, isolating unknown utterances without organizing them into actionable categories~\cite{xu2019open}. To provide more structure, subsequent work framed the problem as NID, attempting to cluster unknown utterances. Initial unsupervised approaches relied on clustering unlabeled data, including early Bayesian nonparametric models that inferred cluster counts without predefining $K$~\cite{xu2015short, crook2009unsupervised}, which often produced coarse boundaries. To improve cluster quality, recent semi-supervised methods incorporate limited prior knowledge from labeled data—such as pairwise similarity constraints or pseudo-label refinement~\cite{shen2021semi, zhang2021discovering, zhang2024new}. However, generating robust representations that generalize to entirely unseen intent distributions remains a bottleneck.
\subsection{Representation Learning for NID}
The success of NID heavily depends on the quality of sentence representations. Contrastive learning has proven effective in natural language processing for producing embeddings with high intra-cluster cohesion and inter-cluster separation~\cite{gao2021simcse, reimers2019sentence}. While applying contrastive fine-tuning directly to LLMs is a common strategy, aggressive fine-tuning can lead to catastrophic forgetting, degrading the model's inherent zero-shot generalization on unseen domains. Unlike end-to-end fine-tuning approaches, our proposed \textbf{TENN} framework mitigates this by applying a lightweight contrastive projector over frozen LLM embeddings, preserving the pretrained model's robustness while tailoring the embedding space specifically for intent clustering.
\subsection{Intent Naming and Evaluation}
Discovering a cluster of novel utterances is insufficient for real-world dialogue systems; developers require interpretable labels to understand user trends and integrate new functionalities. Despite its importance, automated intent naming is often overlooked in NID literature. A few recent studies have attempted to address this, but they typically restrict the output to rigid, predefined templates such as ACTION-OBJECT~\cite{liu2021open, hong2024dial, anderson2024open}. Such templates are often too granular or unnatural for complex domains like banking customer support. In contrast, free-form natural language labels more faithfully capture nuanced intent semantics; for deployments that operate under an established naming convention, the target format can be supplied directly in the LLM prompt to produce compliant labels without modifying any other component of the pipeline.
Furthermore, automated naming exposes a critical flaw in current NID evaluation protocols. The standard reliance on traditional clustering metrics, such as Normalized Mutual Information (NMI) and Adjusted Rand Index (ARI), only measures the structural purity of the grouping~\cite{zhang2023clustering}. These metrics are fundamentally ``semantic-blind''—they cannot verify if the generated label accurately captures the core semantic meaning of the cluster. To bridge this gap, our work introduces a novel LLM-as-a-judge~\cite{zheng2023judging, liu2023g} methodology via the Naming ACC metric, setting a new standard for evaluating the interpretability of discovered intents.

\section{TENN ({\bf T}racking \textbf{E}volving \textbf{N}eeds and \textbf{N}aming)}
\label{sec:TENN}

\subsection{Problem Definition}
We assume a predefined set of known intents $\mathcal{I}_{\text{seen}}$ with labeled training data $\mathcal{D}_{\text{train}} = \{(x_i, y_i) \mid y_i \in \mathcal{I}_{\text{seen}}\}$. In practice, users may express novel intents outside this set, denoted as $\mathcal{I}_{\text{unseen}}$, which are absent during training. The full test distribution is therefore
$\mathcal{D}_{\text{test}} = \{x_i \mid y_i \in \mathcal{I}_{\text{seen}} \cup \mathcal{I}_{\text{unseen}}\}$.

The goal of NID is to handle both:
\begin{compactitem}
    \item \textbf{Seen Intent Recognition}: classify utterances from $\mathcal{I}_{\text{seen}}$ into known labels.
    \item \textbf{Unseen Intent Discovery}: cluster utterances from $\mathcal{I}_{\text{unseen}}$ so that those expressing the same novel intent are grouped together.
\end{compactitem}

This open-world formulation requires balancing supervised recognition and unsupervised discovery, making robust NID particularly challenging.

\subsection{Proposed Framework}

Our proposed framework for NID and automated intent naming, referred to as \textbf{TENN}, consists of training and testing phases illustrated in Fig.~\ref{fig:Proposed_Model}:
\begin{itemize}
    \item \textbf{Training}:
    The training phase refines the embedding space by applying contrastive learning, encouraging utterances with the same intent to form compact intent-relevant representations while separating those of different intents.
    \item \textbf{Testing}:
    The testing phase consists of embedding projection, clustering, and intent naming. By decoupling these stages, the pipeline enables flexible integration of diverse embedding models, projection heads, clustering algorithms, and naming strategies, making NID adaptable and extensible across deployment scenarios.
\end{itemize}

\subsection{Training -- Contrastive Learning for Utterance Projection}\label{sec:model}

As illustrated in Fig.~\ref{fig:Proposed_Model}, our goal is to adapt pretrained LLM-based embeddings to better reflect the semantic structure of intent categories. We achieve this through supervised contrastive learning, which encourages utterances with the same intent to be projected closer together, while pushing apart those with different intents. This approach is designed to balance the trade-off between accurate recognition of seen intents and effective discovery of unseen ones.

Suppose we have a minibatch of $N$ pairs of precomputed embeddings, where $(x_i, x_i^{+})$ denotes the embeddings of the $i$-th anchor and its corresponding positive sample (i.e., an utterance with the same intent). To improve robustness, Gaussian noise is added to the precomputed embeddings of both anchor and positive samples before projection. The injected noise acts as a continuous data augmentation, preventing the lightweight projector from overfitting on the limited known intents:
\begin{equation}
\tilde{x}_i = x_i + \epsilon_i, \quad
\tilde{x}_i^{+} = x_i^{+} + \epsilon_i^{+}, \quad
\epsilon_i, \epsilon_i^{+} \sim \mathcal{N}(0, \sigma^2 \mathbf{I}),
\end{equation}
where $\sigma$ denotes the standard deviation of the Gaussian noise, set to 0.01 in our experiments.

The perturbed embeddings are then passed through the lightweight projector $f(\cdot)$ and the outputs are L2-normalized:
\begin{equation}
h_i = f(\tilde{x}_i), \quad h_i^{+} = f(\tilde{x}_i^{+}).
\end{equation}

We optimize the projector using the normalized temperature-scaled cross-entropy (NT-Xent) loss with in-batch negatives:
\begin{equation}
\ell_i = - \log \frac{\exp\left( \mathrm{sim}(h_i, h_i^{+})/\tau \right)}
{\sum_{j=1}^{N} \exp\left( \mathrm{sim}(h_i, h_j^{+})/\tau \right)},
\end{equation}
where $\tau$ is a temperature hyperparameter and $\mathrm{sim}(a, b)$ denotes the cosine similarity.

\begin{table*}[t!]
\caption{Summary of Used Datasets. (S: Seen; U: Unseen)}
\label{tab:dataset_summary}
\centering
\vspace{2mm}
\setlength{\tabcolsep}{3pt}

\savebox{\tablebox}{%
\begin{tabular}{|l|l|l|l|c|cc|cc|}
\hline
\multirow{2}{*}{\bf Dataset} & \multirow{2}{*}{\bf Language} & \multirow{2}{*}{\bf Domain} & \multirow{2}{*}{\bf Description} & \multirow{2}{*}{\bf Avg. Len} & \multicolumn{2}{c|}{\rule{0pt}{2.6ex}\bf Training}  & \multicolumn{2}{c|}{\bf Testing}\\
 & & & & & \bf \#Sample & \bf \#Intent & \bf \#Sample & \bf \#Intent (S / U) \\
\hline
\rule{0pt}{2.4ex}\textsc{Banking77}~\cite{casanueva2020efficient} & English & Banking & Single-turn text & 12.17 & 5,903 & 50 & 3,080 & 50 / 27\\
\textsc{CSDS}~\cite{lin2021csds} & Simp. Chinese & E-commerce & Multi-turn texts & 79.90 & 6,259 & 50 & 3,167 & 50 / 27\\
\textsc{In-house BankCall} & Trad. Chinese & Banking & Multi-turn ASR & 39.81 & 6,121 & 36 & 2,761 & 36 / 18\\
\hline
\end{tabular}%
}
\resizebox{\textwidth}{!}{\usebox{\tablebox}}
\end{table*}

\subsection{Testing -- Seen Intent Assignment}\label{sec:sid}
During the testing phase, the primary objective is to partition all incoming utterances---encompassing both seen and unseen intents---and establish their underlying semantic mappings. However, applying standard clustering algorithms, such as $K$-means, exclusively to the test set is often insufficient for this task. Such an approach yields cluster identifiers that lack explicit semantic grounding, thereby preventing the automated alignment of clusters with predefined intent labels.

To address this label-alignment challenge, we propose an \textbf{anchor-based joint clustering strategy}---a mechanism absent in prior NID methods, which cluster test utterances in isolation and rely solely on post-hoc optimal assignment (e.g., the Hungarian algorithm) for evaluation. By contrast, after passing all utterances through the trained projector, we merge the projected embeddings of $\mathcal{D}_{\text{test}}$ and $\mathcal{D}_{\text{train}}$ into a single pool of $|\mathcal{D}_{\text{test}}| + |\mathcal{D}_{\text{train}}|$ embeddings and apply the clustering algorithm directly to this combined set. Because test and training embeddings are clustered simultaneously within the same latent space, training samples naturally co-cluster with test samples of the same intent. Since these training samples retain their known intent labels, they serve as semantic anchors that directly reveal the identity of each cluster---grounding cluster semantics at inference time without any post-hoc reassignment. Specifically, we identify clusters corresponding to predefined seen intents by assigning each cluster the majority intent label among its training samples (highlighted in blue from Fig.~\ref{fig:Proposed_Model}). Let the set of clusters be ${C_1, C_2, \dots, C_K}$, and the set of known intent labels is $\mathcal{I}_{\text{seen}}$. The label assigned to each cluster
$C_k$ is:
\begin{equation}
    \hat{y}_k = \arg\max_{y \in \mathcal{I}_{\text{seen}}} |\{x \in C_k \mid \text{label}(x) = y\}|.
\end{equation}

If multiple clusters are assigned the same seen intent label, we retain only the one containing the largest number of seen samples for that label. The remaining clusters are iteratively reassigned: each is relabeled by the next most frequent seen intent among its training samples and re-enters the competition. This process repeats until each seen intent label is held by exactly one cluster, yielding exactly $|\mathcal{I}_{\text{seen}}|$ clusters. Any cluster that fails to secure a unique seen intent label through this process is treated as a candidate unseen intent cluster, as described in Section~\ref{sec:uid}.

\subsection{Testing -- Unseen Intent Discovery and Naming}\label{sec:uid}

After assigning labels to the seen intents, the remaining clusters are treated as candidate unseen intents. We define the set of unseen clusters as the complement of the seen-assigned clusters:
\begin{equation}
C_{\text{unseen}} = \{1, \dots, K'\} \setminus C_{\text{seen}}.
\end{equation}
Clusters in $C_{\text{unseen}}$ are thus regarded as novel intent categories discovered from the test set.

As illustrated in Fig.~\ref{fig:Proposed_Model}, these unseen clusters (highlighted in green) are passed to an LLM to generate descriptive intent names. For each cluster, we randomly sample utterances and prompt the LLM to generate a concise intent label based solely on the cluster's utterances, without access to the known intent taxonomy. This design ensures that the naming process remains generalizable to truly novel intents that lie outside any predefined category structure. For systems operating under established naming conventions, practitioners can specify the target format within the prompt to obtain convention-compliant labels; no architectural changes to the pipeline are required. The full prompt templates are provided in the supplementary material. This process enables automatic labeling of emerging intents, facilitating better interpretability and usability in real-world deployment.

\section{Experiments}
\label{sec:expt}

To thoroughly evaluate the effectiveness of our proposed approach, we conduct extensive experiments on two public benchmark datasets and one proprietary in-house dataset.

\subsection{Datasets}\label{sec: datasets}
We evaluate TENN on three datasets covering diverse domains, languages, and interaction modes. A summary of their statistics is provided in Table~\ref{tab:dataset_summary}.

\textsc{Banking77-OOS}: A standard English single-turn benchmark~\cite{casanueva2020efficient} with 50 seen and
27 unseen intents. The final test set comprises 2,000 seen and 1,080 unseen utterances.

\textsc{CSDS}: A Chinese customer service dataset~\cite{lin2021csds} repurposed for NID. We extract intent-specific multi-turn dialogue spans and select the top 77 frequent intents (min. 50 samples/intent). We randomly designate 50 intents as seen and 27 as unseen, resulting in a test set of 2,087 seen and 1,080 unseen utterances.

\textsc{In-house BankCall}: A real-world, multi-turn banking dataset consisting of 8,882 ASR-transcribed dialogues across 54 intent categories. To simulate open-world deployment, 18 intents are held out as unseen. The test set contains 2,041 seen and 720 unseen dialogues, providing a noisy, high-complexity evaluation environment.

\subsection{Experimental Setup}\label{sec: es}
We evaluate sentence embedding models ranging from classic GloVe~\cite{pennington2014glove} and Transformer-based BERT~\cite{devlin2019bert} to recent LLM-based embeddings. For the latter, we adopt Google's models\footnote{\url{https://cloud.google.com/vertex-ai/docs/generative-ai/embeddings/get-text-embeddings}} (e.g., \texttt{text-\allowbreak embedding-\allowbreak 004}, \texttt{text-\allowbreak multilingual-\allowbreak embedding-\allowbreak 002}) and OpenAI's \texttt{text-\allowbreak embedding-\allowbreak ada-\allowbreak 002}\footnote{\url{https://platform.openai.com/docs/guides/embeddings}}, with embedding dimensions of 768 or 1,536.

In TENN, we use \texttt{text-\allowbreak multilingual-\allowbreak embedding-\allowbreak 002} as the strong baseline performance, though the framework can flexibly integrate alternative embeddings. The embeddings are projected through a single-layer module with Gaussian noise ($\sigma=0.01$) into 256 dimensions and trained via supervised contrastive learning with NT-Xent loss ($\tau=0.05$), optimized using Adam (lr=1e-4, 20 epochs) on labeled seen-intent data. Following the projection, we apply $K$-means clustering to group the utterances within this refined latent space.

For unseen cluster naming, we employ \texttt{Gemini-\allowbreak 2.0-\allowbreak Flash} to generate human-readable intent labels.

\subsection{Baselines}
We reproduce and compare against a range of representative baselines, covering both traditional and recent approaches:
\begin{compactitem}
    \item {\it Pretrained (non-LLM) embedding clustering}:
    We evaluate the classic baseline \textbf{GloVe-KM}, which applies $K$-means over GloVe embeddings, and the standard baseline \textbf{BERT-KM}, which uses either the [CLS] token or mean pooling of token embeddings for sentence representation.

    \item {\it Adapted embedding clustering}:
    \textbf{SimCSE-KM} applies $K$-means over sentence embeddings from supervised SimCSE~\cite{gao2021simcse}, a strong representation learning baseline. We also include \textbf{MTP} and \textbf{MTP-CLNN}~\cite{zhang2022new}, recent methods that perform new intent discovery directly from raw text using contrastive learning and clustering mechanisms.

    \item {\it LLM embedding clustering}:
    We take pre-trained LLM embeddings for clustering. \textbf{text-embedding-004-KM}, \textbf{text-multilingual-embedding-002-KM}, and \textbf{EmbeddingGemma-KM}~\cite{google2025embeddinggemma} use Google's latest embedding models (proprietary and open-source), while \textbf{text-embedding-ada-002-KM} uses OpenAI's embedding model. All variants apply $K$-means clustering on top of the respective sentence embeddings.

    \item {\it Naive LLM prompting}:
    This method operates in two stages: seen intent classification followed by unseen intent induction. In the first stage, the LLM is prompted with either zero-shot or few-shot examples (using three demonstrations) to classify test utterances in batches of 100. Each utterance is either assigned a known intent label or labeled as ``Others'' if no match is found. In the second stage, utterances labeled as ``Others'' are clustered by prompting the LLM to assign each instance to one of at most \( k \) groups, where \( k \) equals the number of total intent categories minus the known intents using numeric cluster labels to enable consistent evaluation.
\end{compactitem}

\subsection{Metrics}\label{Metrics}
We comprehensively evaluate TENN across diverse aspects of the NID task, categorizing the metrics into standard clustering evaluations and proposed new intent discovery metrics.

\subsubsection{Standard Clustering Metrics}
We assess clustering performance using three standard metrics:
Normalized Mutual Information (NMI), Adjusted Rand Index (ARI), and Clustering Accuracy (ACC):

\begin{itemize}
\item \textbf{NMI}: a measure of mutual dependence between predicted clusters and ground-truth labels, invariant to label permutations and robust to class imbalance.
\item \textbf{ARI}: a measure of similarity between predicted and true clusterings, computed by examining all pairs of samples and counting those assigned consistently.
\item \textbf{ACC}: the proportion of correctly assigned samples after determining the optimal one-to-one mapping between predicted clusters and ground-truth labels.
\end{itemize}

\begin{table*}[t]
\centering
\small
\caption{Performance on NID. Best results are marked in \textbf{bold}; second ones are \underline{underlined}, and ``--'' indicates that the method does not support the language of the corresponding dataset. $^\dagger$TENN is built on \textsc{text-multilingual-embedding-002-KM} (row above) with our contrastive projector added; the gap between the two rows isolates the projector's contribution.}
\label{tab:unsupervised-nid}
\begin{tabular}{l|ccc|ccc}
\toprule
\multirow{2}{*}{\textbf{Methods}} & \multicolumn{3}{c|}{\textbf{\textsc{Banking77}}} & \multicolumn{3}{c}{\textbf{\textsc{CSDS}}} \\
 & NMI & ARI & ACC & NMI & ARI & ACC \\
\midrule
GloVe-KM~\cite{pennington2014glove} & 0.4874 & 0.1279 & 0.2711 & -- & -- & -- \\
BERT-KM~\cite{devlin2019bert} & 0.3569 & 0.0524 & 0.1675 & 0.3048 & 0.0360 & 0.1339 \\
BERT-KM (mean pooling)~\cite{devlin2019bert} & 0.4869 & 0.1456 & 0.2766 & 0.3441 & 0.0556 & 0.1576 \\
Unsupervised SimCSE-KM~\cite{gao2021simcse} & 0.5523 & 0.2022 & 0.3458 & 0.3947 & 0.0831 & 0.2033 \\
Supervised SimCSE-KM~\cite{gao2021simcse} & 0.8266 & 0.6027 & \underline{0.7386} & \underline{0.5127} & 0.1796 & 0.3224 \\
MTP (unsupervised)~\cite{zhang2022new} & 0.7360 & 0.4241 & 0.5411 & -- & -- & -- \\
MTP-CLNN (unsupervised)~\cite{zhang2022new} & 0.7706 & 0.4769 & 0.5920 & -- & -- & -- \\
EmbeddingGemma-KM~\cite{google2025embeddinggemma} & 0.6293 & 0.2692 & 0.4292 & 0.3123 & 0.0367 & 0.1326 \\
text-embedding-004-KM & \underline{0.8464} & \underline{0.6176} & 0.7244 & 0.1854 & 0.0059 & 0.0840 \\
text-embedding-ada-002-KM & 0.7852 & 0.4995 & 0.6370 & 0.4843 & 0.1437 & 0.2877 \\
Naive LLM Prompting (Zero-Shot) & 0.6861 & 0.3709 & 0.5044 & 0.4788 & 0.1643 & 0.3060 \\
Naive LLM Prompting (Few-Shot) & 0.7316 & 0.4351 & 0.5555 & 0.5081 & \underline{0.1964} & \underline{0.3521} \\
\midrule
text-multilingual-embedding-002-KM & 0.8397 & 0.6108 & 0.7162 & 0.4731 & 0.1304 & 0.2725 \\
\textbf{TENN$^\dagger$ (Ours)} & \textbf{0.8706} & \textbf{0.6885} & \textbf{0.7868} & \textbf{0.5267} & \textbf{0.2076} & \textbf{0.3568} \\
\bottomrule
\end{tabular}
\vspace{-2mm}
\end{table*}

\subsubsection{New Intent Discovery Metrics (Proposed)}
While NMI, ARI, and ACC provide a holistic view of clustering quality, they have two key limitations in the NID setting. First, these metrics rely on post-hoc optimal label alignment (e.g., the Hungarian algorithm), which maximizes the global mapping between predicted clusters and ground-truth labels. This can mask poor performance on individual intent categories. Second, they treat all clusters uniformly, making it impossible to assess seen intent recognition and unseen intent discovery separately. To address these limitations, we propose three metrics tailored to our framework's dual objectives. For seen intents, the cluster-to-label alignment follows the anchor-based strategy described in Section~\ref{sec:sid}. For unseen intents, we establish a rigorous semantic alignment protocol using an LLM-as-a-Judge~\cite{zheng2023judging}. Specifically, the LLM performs a strict one-to-one semantic matching between the system-generated names and the ground-truth unseen intent labels. Each generated name can be matched to at most one ground-truth label. We denote the matched ground-truth label for an unseen cluster $c$ as $\hat{l}_c$, and set $\hat{l}_c$ = None if no semantic equivalence exists. Based on these two alignment strategies, we define:

\begin{compactitem}
    \item \textbf{Seen Intent Recognition Accuracy (Seen ACC)}: The proportion of test samples whose ground-truth label belongs to $\mathcal{I}_{\text{seen}}$ that are correctly assigned to their corresponding seen cluster. Let $\hat{C}_l$ denote the specific cluster assigned to the seen intent label $l$. The metric is defined as:

{\small
\begin{equation}
    \text{Seen ACC} = \frac{\sum_{l \in \mathcal{I}_{\text{seen}}} |\{x \in \hat{C}_l \mid \text{label}(x) = l\}|}{|\{x \in \mathcal{D}_{\text{test}} \mid \text{label}(x) \in \mathcal{I}_{\text{seen}}\}|}
\end{equation}
}
    \item \textbf{Unseen Intent Discovery Accuracy (Unseen ACC)}: The proportion of unseen test samples correctly recovered through the LLM-based alignment. For every unseen cluster $c \in C_{\text{unseen}}$ with a valid semantic match ($\hat{l}_c \neq \text{None}$), we aggregate the samples whose true label aligns with $\hat{l}_c$:

{\small
\begin{equation}
    \text{Unseen ACC} = \frac{\sum_{\substack{c \in {C}_{\text{unseen}} \\ \hat{l}_c \neq \text{None}}} |\{x \in c \mid \text{label}(x) = \hat{l}_c\}|}{|\{x \in \mathcal{D}_{\text{test}} \mid \text{label}(x) \in \mathcal{I}_{\text{unseen}}\}|}
\end{equation}
}

    \item \textbf{Naming Accuracy (Naming ACC)}: The proportion of unseen clusters whose automatically generated intent name is successfully matched to a ground-truth label by an LLM judge:

{\small
\begin{equation}
    \text{Naming ACC} = \frac{|\{c \in {C}_{\text{unseen}} \mid \hat{l}_c \neq \text{None}\}|}{|{C}_{\text{unseen}}|}
\end{equation}
}
\end{compactitem}

To validate the reliability of the LLM-as-a-judge label mapping protocol underlying both Naming ACC and Unseen ACC, we conduct a human evaluation with banking-domain experts. The task requires experts to perform one-to-one semantic matching between a large set of generated labels and ground-truth candidates, which is inherently subjective and challenging. An agreement rate of 70.74\% with LLM judge decisions confirms the protocol as a dependable proxy for human assessment.

\section{Results}
\label{sec:results}

\subsection{New Intent Discovery Results}

We evaluate a wide range of baselines and state-of-the-art methods for the NID task across two benchmarks, as shown in Table~\ref{tab:unsupervised-nid} and Table~\ref{tab:inhouse-results}. For clarity, the suffix ``-KM'' denotes the use of $K$-means clustering, while the method name prefix indicates the underlying sentence embedding model.

Among the baselines, text-embedding-004-KM achieves a strong NMI of 0.8464 on Banking77, outperforming most unsupervised and even some supervised methods. Notably, text-multilingual-embedding-002-KM demonstrates consistent performance across both English and Chinese datasets, making it our choice of backbone for the proposed TENN framework.

With the addition of our contrastive learning-based module, TENN significantly improves clustering quality across all testing environments. In terms of ACC, TENN yields relative improvements of 9.85\%, 30.94\%, and 66.35\% over its backbone on Banking77, CSDS, and In-house BankCall, respectively. An ablation comparing with- and without-projector variants, provided in the supplementary material, confirms this gain stems from the projector rather than backbone choice. It is worth noting that absolute performance is lower on CSDS and In-house BankCall compared to Banking77. This gap is primarily attributed to the increased complexity of multi-turn dialogues and, in the case of the in-house dataset, the presence of noisy ASR transcripts. These factors introduce substantial contextual noise and dilute the core intent signal, making discovery significantly more challenging than in single-turn text environments.

Despite these challenges, the relative gains of TENN are more substantial in complex scenarios, reaching 66.35\% on the noisy In-house BankCall dataset. This trend suggests that the framework's effectiveness becomes more apparent as the inherent difficulty of the task increases. Compared to Supervised SimCSE-KM, TENN yields relative ACC gains of 6.52\% and 10.67\% on Banking77 and CSDS, respectively. Furthermore, on the two public benchmarks, TENN consistently outperforms Naive LLM Prompting (both Zero-shot and Few-Shot). These results demonstrate that a specialized embedding-based approach---refined through contrastive learning---is more effective for NID than direct text-based reasoning via LLMs. By mapping dialogues into a discriminative latent space, TENN can better capture intent-specific features in noisy, long-context scenarios where pure textual prompts often fail to resolve clear intent boundaries.

In summary, TENN achieves the best overall performance across all benchmarks. Its modular design ensures adaptability to future advancements in representation learning, providing a scalable and effective solution for open-world intent discovery.

\begin{table}[t]
\centering
\small
\caption{Performance on NID (IN-HOUSE BANKCALL only). Best results are marked in \textbf{bold}; second ones are \underline{underlined}. $^\dagger$TENN is built on \textsc{text-multilingual-embedding-002-KM} (row above) with our contrastive projector added; the gap between the two rows isolates the projector's contribution.}
\label{tab:inhouse-results}
\savebox{\tablebox}{%
\begin{tabular}{l|ccc}
\toprule
\multirow{2}{*}{\textbf{Methods}} & \multicolumn{3}{c}{\textbf{\textsc{In-house BankCall}}} \\
 & NMI & ARI & ACC \\
\midrule
BERT-KM & 0.2733 & 0.0421 & 0.1592 \\
BERT-KM (mean pooling) & 0.3015 & 0.0652 & 0.1968 \\
EmbeddingGemma-KM & 0.2853 & 0.0438 & 0.1676 \\
\midrule
\shortstack[l]{text-multilingual-\\embedding-002-KM} & \underline{0.4672} & \underline{0.1530} & \underline{0.3180} \\
\textbf{TENN$^\dagger$ (Ours)} & \textbf{0.6820} & \textbf{0.3342} & \textbf{0.5290} \\
\bottomrule
\end{tabular}}
\resizebox{\columnwidth}{!}{\usebox{\tablebox}}
\end{table}

\begin{table}[t!]
\centering
\caption{NID and naming performance (\%).}
\label{tab:naming_results}
\vspace{1mm}
\begin{tabular}{lccc}
\toprule
\textbf{Dataset} & \textbf{Seen} & \textbf{Unseen} & \textbf{Naming} \\
\midrule
\textsc{Banking77}~\cite{casanueva2020efficient} & 88.03 & 48.67 & 82.59 \\
\textsc{CSDS}~\cite{lin2021csds}  & 47.96 & 17.43 & 69.26 \\
\textsc{In-house BankCall} & 38.26 & 73.21 & 81.37 \\
\bottomrule
\end{tabular}
\end{table}

\begin{CJK}{UTF8}{gbsn}
\begin{table}[t]
\small
\centering
\caption{Examples of reference intent labels and the corresponding cluster names automatically generated by TENN.
For CSDS and In-house BankCall, English translations are provided in parentheses.}
\label{tab:label_mapping}
\vspace{1mm}
\savebox{\tablebox}{%
\begin{tabular}{ll}
\toprule
\textbf{Human-Annotated Labels} & \textbf{TENN-Derived Labels (Ours)} \\
\midrule
\multicolumn{2}{l}{\textbf{\textsc{Banking77}}~\cite{casanueva2020efficient}} \\
topping\_up\_by\_card & AccountTopUp \\
card\_acceptance      & Card Acceptance Locations \\
age\_limit            & Account Age Requirements Inquiry \\
\midrule
\multicolumn{2}{l}{\textbf{\textsc{CSDS}}~\cite{lin2021csds}} \\
查看发票      & 发票查询/开具 \\
{\footnotesize(View Invoice)} & {\footnotesize(Invoice Inquiry/Issuance)} \\
物流全程跟踪 & 订单物流查询 \\
{\footnotesize(Track Shipment)} & {\footnotesize(Order Logistics Inquiry)}\\
如何取消订单 & 订单取消或退款相关问题 \\
{\footnotesize(How to Cancel an Order)} & {\footnotesize(Order Cancellation \& Refund)}\\
\midrule
\multicolumn{2}{l}{\textbf{\textsc{In-house BankCall}}} \\
{\CJKfamily{bsmi}掛失物品}      & {\CJKfamily{bsmi}卡片掛失} \\
{\footnotesize(Report Lost Item)} & {\footnotesize(Card Loss Report)} \\
{\CJKfamily{bsmi}詢問帳單產生費用}      & {\CJKfamily{bsmi}信用卡違約金查詢} \\
{\footnotesize(Inquire About Billing Charges)} & {\footnotesize(Credit Card Penalty Fee Inquiry)} \\
{\CJKfamily{bsmi}申請貸款}      & {\CJKfamily{bsmi}貸款諮詢} \\
{\footnotesize(Apply for a Loan)} & {\footnotesize(Loan Consultation)} \\
\bottomrule
\end{tabular}
}
\resizebox{\columnwidth}{!}{\usebox{\tablebox}}
\end{table}
\end{CJK}

\subsection{New Intent Discovery and Naming Results}

Table~\ref{tab:naming_results} reports the performance for intent discovery and naming across the evaluated benchmarks. TENN achieves a Naming Accuracy (Naming ACC) between 69.26\% and 82.59\%, demonstrating its efficacy in generating semantically appropriate labels for newly discovered intents. Notably, the high Naming ACC on the In-house BankCall dataset (81.37\%) underscores the framework's capability to provide interpretable results even in the presence of noisy ASR transcripts---a scenario where standard clustering outcomes are often difficult to characterize semantically.

Representative examples of the generated labels are provided in Table~\ref{tab:label_mapping}. The TENN-derived names align closely with human-annotated ground truth while frequently providing additional descriptive detail. For instance, on \textsc{Banking77}, TENN produces labels such as ``Card Acceptance Locations''---human-readable names aligned with service functionalities that domain practitioners can act on directly, without manual inspection. This interpretability is instrumental for real-world deployment, enabling developers to understand and refine intent taxonomies with minimal annotation effort.

\subsection{Cluster Granularity and \texorpdfstring{$K$}{K} Sensitivity}

Analysis of the clustering behavior on \textsc{Banking77} indicates that TENN frequently identifies intents at a finer granularity than the reference annotations. To examine sensitivity to $K$, we evaluated clustering across $K \in \{77, 100, 120, 150, 200\}$: NMI declines only marginally (0.865 to 0.828), while average cluster purity generally increases with $K$, indicating that additional clusters reflect genuine semantic sub-divisions rather than fragmentation noise. For instance, the \texttt{transaction\_charged\_twice} intent is consistently partitioned into three coherent sub-clusters at $K{=}150$: direct assertive complaints (\emph{``I got double charged''}), repeated-charge patterns (\emph{``charged more than once for the same transaction''}), and contextual reports (\emph{``so many pending and duplicated transactions''}). While we strictly follow the ground-truth $K$ for \textsc{Banking77} to ensure experimental comparability, these results suggest that a fixed $K$ may be overly restrictive for capturing latent linguistic nuances. In practical deployments such as the \textsc{In-house BankCall} application, $K$ can be treated as a flexible hyperparameter, allowing organizations to select a larger $K$ to uncover sub-topic trends that provide more actionable insights for operational maintenance.

\section{Conclusion}
\label{sec:conclusion}

We presented \textbf{TENN}, a novel framework for open-world NID and automated intent naming in dialogue systems.
By combining frozen LLM-based embeddings with contrastive learning on known-intent data, TENN produces refined representations that yield well-separated clusters for both seen and unseen intents. It further leverages LLMs to assign human-readable names to discovered clusters, addressing the often-overlooked challenge of interpretability in real-world deployment. Unlike prior methods that rely on rigid templates or ignore naming altogether, TENN explicitly targets emerging intent discovery and naming. Our proposed naming-based evaluation framework offers a more faithful assessment of discovery quality. Experiments across multilingual benchmarks and a real-world ASR-transcribed banking dataset show that TENN achieves state-of-the-art performance on most metrics, demonstrating strong generalization, robustness, and practical value in open-world conversational AI.

\section{Limitations}
\label{sec:limitations}
TENN provides a valuable framework for open-world intent discovery in conversational AI systems. While it demonstrates robust performance across diverse settings, our current experimental setup simplifies the temporal complexity of operational environments by introducing unseen intents simultaneously in an offline batch process, rather than simulating their incremental emergence over time. This consideration suggests a productive direction for future research, including the evaluation of temporal intent evolution in online streaming systems.

\section*{Acknowledgments}
This work was supported by Taiwan's National Science and Technology Council (NSTC) and the Ministry of Education's Higher Education Sprout Project (Featured Area Research Center Program) under Grants 112-2223-E-002-012-MY5, 115-2628-E-002-023-MY4, and 115L900901. It is also partly supported by the Esun-NTU Collaboration Project.
Google Gemini and Anthropic Claude were used as AI writing assistants to help polish grammar and phrasing throughout the manuscript; all technical content, experiments, analysis, and conclusions are the authors' own.

\bibliographystyle{IEEEbib}
\bibliography{refs}

\end{document}